\documentclass[letterpaper]{article}
\usepackage[ccby]{aaai2027}
\usepackage[hyphens]{url}
\usepackage{amsmath}
\usepackage{amssymb}
\usepackage{graphicx}
\usepackage{booktabs}
\usepackage{array}
\usepackage{natbib}
\usepackage{caption}
\usepackage{placeins}

\begin{document}

\title{Adaptive Knot Quantization with Usage-Weighted Error \\ for Efficient Look-Up Table Compression \\ in Image Super-Resolution}

\author{
	Yuheng Xu\textsuperscript{1}, Jie Liu\textsuperscript{1,2}\corresponding, Tong Lu\textsuperscript{1}
}
\affiliations{
	\textsuperscript{1}State Key Laboratory for Novel Software Technology, Nanjing University, China\\
	\textsuperscript{2}School of Intelligence Science and Technology, Nanjing University, China\\
	652026330028@smail.nju.edu.cn, \{liujie, lutong\}@nju.edu.cn
}

\maketitle

\begin{abstract}
	Look-Up Table (LUT) based methods have emerged as a promising paradigm for efficient image super-resolution by replacing expensive convolution operations with fast memory lookups. However, the storage requirements of LUT-based models remain a critical bottleneck for deployment on resource-constrained edge devices. The state-of-the-art LUT-based method, ShiftLUT, uses Error-bounded Adaptive Sampling (EAS) to compress individual LUTs by selecting a uniform sampling stride under a per-LUT error tolerance, but its uniform stride assumption ignores the curvature of learned LUT functions and its error calculation ignores the query frequency distribution across input indices. In this paper, we propose two novel methods to compress LUTs. First, \textbf{Adaptive Knot Quantization (AKQ)} replaces uniform-stride quantization with adaptive knot placement, allocating more samples where the LUT function exhibits high curvature and fewer where it is near-linear. Second, \textbf{Usage-Weighted Error (UWE)} enhances the interpolation error calculation with a query-frequency-weighted error objective, so rarely queried indices do not dominate the compression decision. Combining our proposed AKQ and UWE with EAS reduces LUT storage from 107.52~KiB to 33.38~KiB---a 69.0\% reduction---with almost no PSNR drop.
\end{abstract}

\begin{links}
\link{Code}{https://tangled.org/superkenvery.tngl.sh/akq-uwe}
\end{links}

\section{Introduction}

\begin{figure}[t]
	\centering
	\includegraphics{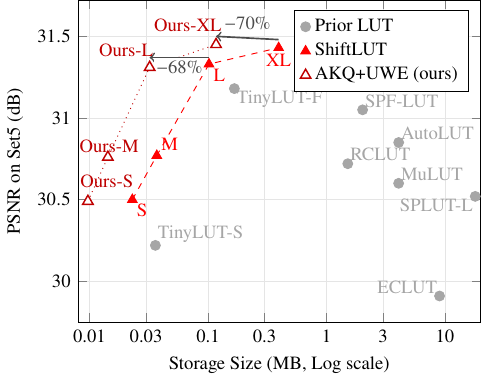}
	\caption{Storage--accuracy comparison on Set5 for $4\times$ super-resolution. Our method moves ShiftLUT models leftward with negligible PSNR loss, and the XL variant improves the accuracy frontier while remaining storage similar to L variant without AKQ or UWE.}
	\label{fig:storage_psnr}
\end{figure}

Single Image Super-Resolution (SISR) aims to reconstruct a high-resolution image from a low-resolution input. While deep neural networks \cite{dong2014learning,dong2016accelerating,kim2016accurate,lim2017enhanced,ahn2018fast,zhang2018image,liang2021swinir,chen2023hat,chen2024comparative,lei2024dvmsr} have achieved impressive performance on this task, their computational demands hinder deployment on resource-constrained devices such as smartphones and IoT platforms. To address this limitation, Look-Up Table (LUT) based methods \cite{jo2021practical,li2022mulut,ma2022learning,li2024look,li2024tinylut,huang2023hundred,DBLP:conf/cvpr/ZengYXHSZW26,xu2025autolut} have emerged as an efficient alternative, replacing costly convolution operations with precomputed table lookups during inference.

However, the same property that makes LUTs fast also makes them difficult to scale: a table must explicitly represent the input--output relation over its indexing domain, so LUT storage grows exponentially with the number of indexing entries.

Recent works have addressed this through two main strategies: reducing the number of indexing entries by decomposing high-dimensional LUTs into collections of 1D LUTs \cite{li2024tinylut,DBLP:conf/cvpr/ZengYXHSZW26}, and reducing the data range of indexing entries through clever compression and decomposition \cite{ma2022learning,li2024look}. ShiftLUT \cite{DBLP:conf/cvpr/ZengYXHSZW26} utilizes both strategies and further introduces Error-bounded Adaptive Sampling (EAS), a compression technique that selects an optimal uniform sampling stride for each LUT under an error tolerance. However, EAS makes two limiting assumptions: (1)~it enforces a \emph{uniform} sampling stride across the entire LUT domain, and (2)~it treats all input indices as equally important when computing interpolation error.

These assumptions are convenient but restrictive. In this paper, we identify and exploit two sources of non-uniformity that EAS overlooks. First, learned LUT functions are near-linear in some regions and sharply nonlinear in others, so storage should concentrate on the turning points of the curve rather than being spent uniformly. Second, the LUT input distribution of natural images is highly non-uniform, with some indices queried orders of magnitude more often than others, so interpolation error should account for query frequency. Building on these two ideas, we achieve a state-of-the-art storage--performance trade-off, as shown in Figure~\ref{fig:storage_psnr}. Our contributions are as follows:

\begin{itemize}
	\item We propose \textbf{Adaptive Knot Quantization (AKQ)}, which replaces uniform EAS strides with arbitrarily spaced knots, allocating storage to sharply nonlinear parts of the curve while aggressively skipping near-linear parts.
	\item We introduce \textbf{Usage-Weighted Error (UWE)}, which incorporates calibration-set query statistics into the interpolation-error computation instead of treating all LUT indices equally.
	\item We demonstrate that the combined \textbf{AKQ+UWE} method reduces LUT storage by 69.0\% relative to the ShiftLUT EAS baseline while maintaining PSNR drop within 0.05~dB across all standard benchmarks.
\end{itemize}

\begin{figure}[b]
	\centering
	\includegraphics[width=0.98\columnwidth]{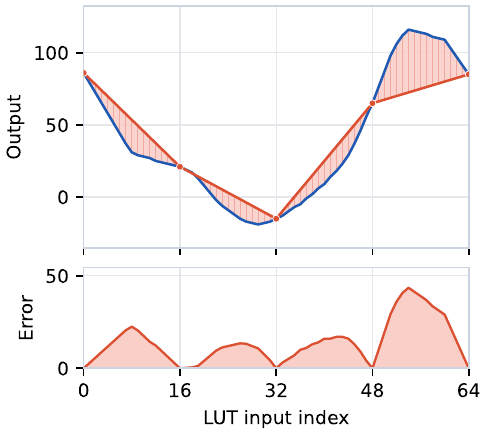}
	\caption{How EAS measures interpolation error between dense and interpolated LUT values. The dense LUT (drawn in blue) is compared with its uniform stride-16 interpolation (drawn in red) in the upper panel; the lower panel shows the same error as residual magnitude.
	}
	\label{fig:eas_error}
\end{figure}

\begin{figure*}[t]
	\centering
	\includegraphics[width=\textwidth]{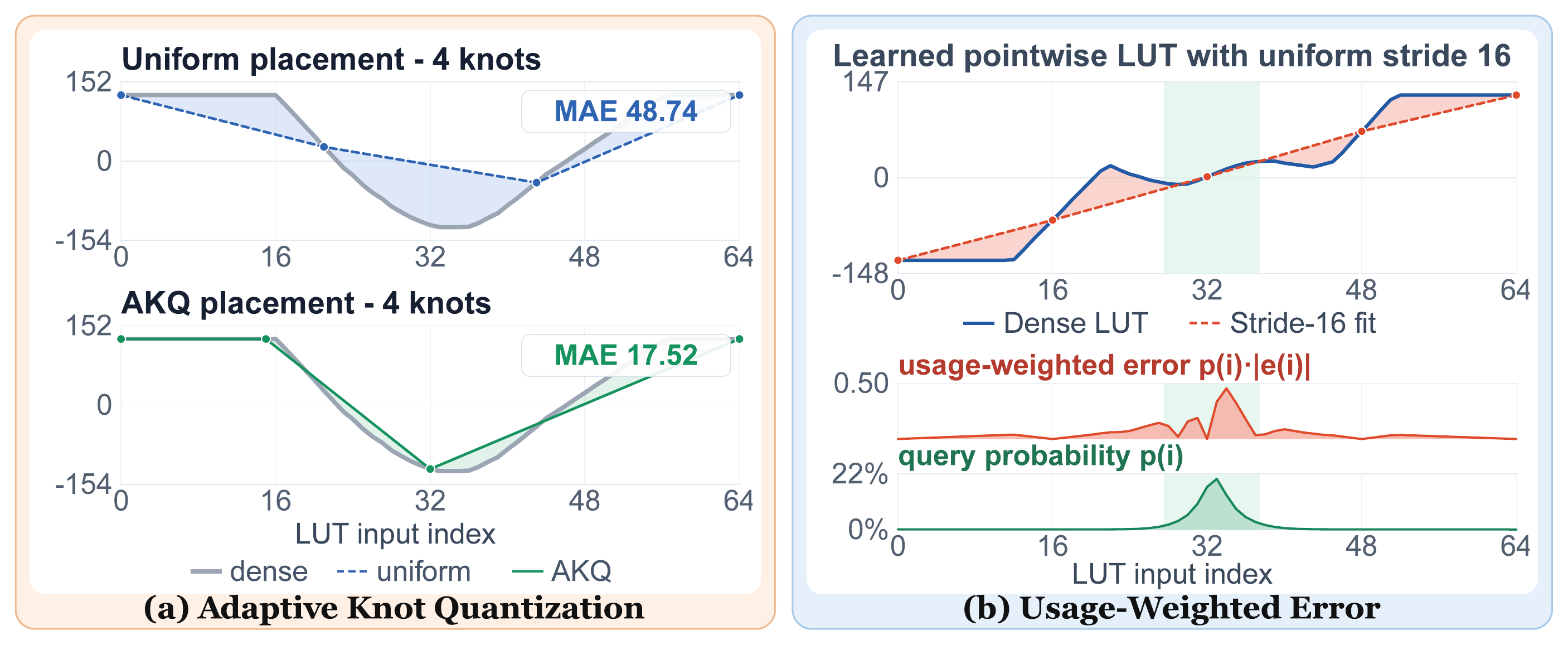}
	\caption{Adaptive Knot Quantization and Usage-Weighted Error. (a) AKQ allows arbitrary position for each knot; adaptive knots better track nonlinear regions and reduce interpolation MAE. (b) UWE on a learned pointwise LUT from the ShiftLUT-L checkpoint. For given $stride=16$, the interpolation error is shown in red in the top panel; the middle panel shows the usage-weighted error $p(i)\,|e(i)|$, obtained by weighting the residual with the query probability $p(i)$ shown in the bottom panel.}
	\label{fig:akq_uwe}
\end{figure*}

\section{Related Work}

\subsection{LUT-Based Image Super-Resolution}

SR-LUT \cite{jo2021practical} pioneered LUT-based super-resolution by caching learned patch-wise mappings for efficient table-lookup inference, but its storage grows exponentially with the number of indexed pixels. MuLUT \cite{li2022mulut} enlarges the effective receptive field using complementary LUTs and rotation ensembles, while SPLUT \cite{ma2022learning} and HKLUT \cite{huang2023hundred} reduce storage through structured tables, bit decomposition, and compact organization. More recent methods improve feature aggregation or table construction, including SPF-LUT \cite{li2024look}, AutoLUT \cite{xu2025autolut}, RCLUT \cite{liu2023reconstructed}, and ECLUT \cite{yin2024efficient}. TinyLUT \cite{li2024tinylut} replaces high-dimensional tables with 1D LUTs, reducing storage growth from exponential to linear. Building on this direction, ShiftLUT \cite{DBLP:conf/cvpr/ZengYXHSZW26} adapts feature-shifting ideas \cite{wu2018shift,lin2019tsm,he2019addressnet,zhang2023boosting,li2023simple} to expand the receptive field with negligible overhead; LUTs have also been used for image retouching \cite{yang2024taming}.

\subsection{LUT Compression Techniques}

LUT compression uses uniform sampling \cite{jo2021practical,li2022mulut}, bit decomposition \cite{ma2022learning}, diagonal-first compression \cite{li2024look}, and compact layouts \cite{huang2023hundred}. For 1D LUTs, TinyLUT's DDM \cite{li2024tinylut} compresses activation ranges during training. ShiftLUT's EAS \cite{DBLP:conf/cvpr/ZengYXHSZW26} selects the largest admissible uniform stride per LUT at export.

\citet{DBLP:journals/cacm/Bellman61a} used dynamic programming for piecewise-linear curve approximation. AdaInt \cite{DBLP:conf/cvpr/YangJJXC22} learns nonuniform sampling intervals for fixed-size 3D LUTs. AdaQuant \cite{DBLP:conf/icml/HubaraNHBS21} uses calibration data to minimize layer-output reconstruction error in post-training quantization. These works inspire finer LUT compression designs.

\section{Method}

\subsection{Preliminaries: ShiftLUT and EAS}

ShiftLUT \cite{DBLP:conf/cvpr/ZengYXHSZW26} is an efficient image restoration architecture built from stacks of 1D LUT modules, organized into pointwise (channel-mixing) and depthwise (spatial) LUT layers in the spirit of depthwise-separable convolutions \cite{chollet2017xception,zhang2018shufflenet}. An 8-bit input feature is split into 6 MSB bits and 2 LSB bits. For an MSB LUT, let $D=64$ denote the number of runtime query indices $i\in\{0,\ldots,D-1\}$; the exporter evaluates the learned mapping at $D+1$ positions, $T[0],\ldots,T[D]$. A smooth LUT can be subsampled at a coarse stride and reconstructed by linear interpolation, but learned LUTs differ widely in smoothness, so one stride shared by all LUTs would leave excessive error on some and wasted storage on others. EAS therefore targets interpolation error $\varepsilon$ rather than stride: each LUT independently uses the largest candidate stride $s\in\{1,2,4,8,16\}$ whose error stays below $\varepsilon$. Under stride $s>1$, only the entries $T[0],T[s],\ldots,T[D]$ are stored, and a query at index $i$ is reconstructed as:
\begin{equation}
	Q_s(i) = (1 - \alpha_i) \cdot T[s \lfloor i/s \rfloor] + \alpha_i \cdot T[s(\lfloor i/s \rfloor + 1)],
\end{equation}
where $\alpha_i = (i \bmod s) / s$. The interpolation error for stride $s$ is shown in Figure~\ref{fig:eas_error}. Formally:
\begin{equation}
	\text{Error}(s) = \frac{s}{s-1} \cdot \frac{1}{D} \sum_{i=0}^{D-1} \big| T[i] - Q_s(i) \big|, \quad s>1. \label{eq:uniform_error}
\end{equation}
The factor $s/(s-1)$ renormalizes the mean over the interpolated indices only, since values at multiples of $s$ are stored exactly and have no interpolation error. Equation~\eqref{eq:uniform_error} excludes the dense case $s=1$, where nothing is interpolated and the error is trivially zero. EAS selects the largest candidate $s^*>1$ satisfying $\text{Error}(s^*) < \varepsilon$; if none qualifies, it falls back to $s^*=1$, storing only the $D$ runtime values $T[0],\ldots,T[D-1]$. At load time, either representation is expanded to all $D$ runtime values, enabling direct per-pixel lookup without runtime interpolation.

\subsection{Adaptive Knot Quantization}

While EAS achieves strong compression, its restriction to uniform strides is suboptimal when the LUT function exhibits spatially varying curvature. For example, a function that is sharply nonlinear in a small region but near-linear elsewhere could be accurately represented with dense samples only near the bend, yet EAS forces a single stride across the entire LUT domain, as shown in Figure~\ref{fig:akq_uwe}(a). We therefore introduce \textbf{Adaptive Knot Quantization (AKQ)}, which keeps the error-bounded quantization objective of EAS but replaces the uniform stride with arbitrarily spaced knots.


\textbf{Problem Formulation.} Under vanilla EAS with $s=16$, an MSB LUT with $D=64$ runtime query indices stores exactly five values at $x=0,16,32,48,64$. If the LUT function has a localized turning point near $x=8$ and is nearly linear elsewhere, vanilla EAS must choose a smaller global stride (e.g., $8$) to preserve that single region, unnecessarily using dense sampling in nearly linear regions. AKQ generalizes EAS by selecting \textbf{arbitrarily spaced knots} $0 = k_0 < k_1 < \cdots < k_m = D$ from the discrete positions $\{0,\ldots,D\}$, with the two endpoints always retained. The stored knots define a reconstructed LUT $\hat{T}$: for any runtime index $i$ between two consecutive knots $k_j$ and $k_{j+1}$, the value is recovered by linear interpolation,
\begin{equation}
    \begin{aligned}
		\hat{T}(i) &= T[k_j] + \frac{i - k_j}{k_{j+1} - k_j} \big( T[k_{j+1}] - T[k_j] \big), \\
		&\qquad k_j \le i \le \min(k_{j+1},D-1).
    \end{aligned}
\end{equation}
We measure reconstruction quality by the mean absolute error over the full domain,
\begin{equation}
	\text{MAE} = \frac{1}{D} \sum_{i=0}^{D-1} \big| T[i] - \hat{T}(i) \big|,
\end{equation}
which is the quantity our error budget $\varepsilon$ bounds.

\textbf{Finding the best Knot Placement.} Given a fixed number of knots $K$ (or equivalently, $K-1$ segments), we seek the knot placement that minimizes the total error $\sum_i |T[i] - \hat{T}(i)|$ (equivalently, the MAE). Because the endpoints are fixed, brute force would require testing $\binom{D-1}{K-2}$ choices of internal knots. Instead, the additivity of the errors over consecutive knot segments gives the problem optimal substructure and allows an exact dynamic program. Let $\text{DP}[p,b]$ denote the minimum total error when approximating the LUT with $p$ consecutive linear segments, with the final segment ending at knot $b$. The complete approximation ends at the extra endpoint $D$, so its final state is $\text{DP}[p,D]$. The recurrence places the previous knot at the best position $a$:
\begin{equation}
	\text{DP}[p, b] = \min_{a < b} \big\{ \text{DP}[p-1, a] + e(a, b) \big\},
\end{equation}
with base case $\text{DP}[1, b] = e(0, b)$, and backpointers recover the optimal knot positions.

\begin{figure}[t]
	\centering
	\includegraphics[width=0.98\columnwidth]{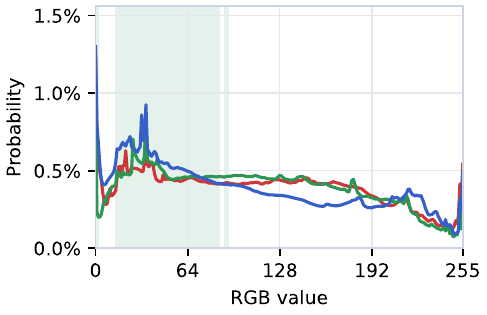}
	\caption{The DIV2K RGB intensity distribution is highly non-uniform. The histogram is computed from the first 100 DIV2K HR images. Highlighted bands (RGB values 0--2, 14--86, and 90--92) are automatically detected as bins in the top 30\% of the smoothed combined RGB distribution, motivating usage-weighted error.}
	\label{fig:rgb_hist}
\end{figure}

\begin{table*}[t]
	\centering
	\renewcommand{\arraystretch}{1.0}
	{\fontsize{9pt}{11pt}\selectfont
	\setlength{\tabcolsep}{0.7mm}
	\begin{tabular}{|l|ccc|ccccc|}
		\hline
		Method & Storage Size & Runtime & RF & Set5 & Set14 & BSDS100 & Urban100 & Manga109 \\
		\hline \hline
		FSRCNN & 48KB & 350ms & $17 \times 17$ & 30.71/0.8656 & 27.60/0.7543 & 26.96/0.7129 & 24.61/0.7263 & 27.90/0.8610 \\
		VDSR & 2660KB & 13681ms & $41 \times 41$ & 31.35/0.8830 & 28.02/0.7680 & 27.29/0.7260 & 25.18/0.7540 & 28.50/0.8812 \\
		QuickSRNet-S & 33.3KB & 128ms & $9 \times 9$ & 30.91/0.8746 & 27.85/0.7627 & 27.06/0.7183 & 24.76/0.7373 & 28.18/0.8730 \\
		\hline \hline
		SPLUT-L & 18432KB & 265ms & $5 \times 5$ & 30.52/0.8630 & 27.54/0.7520 & 26.87/0.7090 & 24.46/0.7191 & 27.70/0.8581 \\
		MuLUT (ECCV'22) & 4159KB & 242ms & $9 \times 9$ & 30.60/0.8653 & 27.60/0.7541 & 26.86/0.7110 & 24.46/0.7194 & 27.90/0.8633 \\
		MuLUT+AutoLUT (CVPR'25) & 4165KB & 244ms & $17 \times 17$ & 30.85/0.8699 & 27.77/0.7584 & 26.96/0.7144 & 24.60/0.7257 & 28.27/0.8706 \\
		RCLUT (ICCV'23) & 1549KB & 232ms & $27 \times 27$ & 30.72/0.8677 & 27.67/0.7577 & 26.95/0.7154 & 24.57/0.7253 & 28.05/0.8655 \\
		SPF-LUT+DFC (CVPR'24) & 2066KB & --- & $21 \times 21$ & 31.05/0.8755 & 27.88/0.7632 & 27.08/0.7190 & 24.81/0.7357 & 28.58/0.8779 \\
		ECLUT (AAAI'24) & 9216KB & 41ms & $21 \times 21$ & 29.91/0.8461 & 27.14/0.7419 & 26.61/0.7019 & 23.98/0.6977 & 26.96/0.8362 \\
		HKLUT-S (IJCAI'24) & 100KB & --- & --- & 30.35/0.859 & 27.39/0.748 & 26.73/0.706 & 24.23/0.711 & 27.38/0.852 \\
		HKLUT-L (IJCAI'24) & 112.5KB & --- & --- & 30.41/0.860 & 27.44/0.749 & 26.78/0.707 & 24.27/0.713 & 27.51/0.854 \\
		TinyLUT-S (NIPS'24) & 37KB & 29ms & $5 \times 5$ & 30.22/0.8535 & 27.33/0.7450 & 26.71/0.7042 & 24.19/0.7066 & 27.21/0.8458 \\
		TinyLUT-F (NIPS'24) & 171KB & 146ms & $33 \times 33$ & 31.18/0.8771 & 28.01/0.7630 & 27.13/0.7184 & 24.92/0.7397 & 28.83/0.8798 \\
		\hline \hline
		ShiftLUT-S (CVPR'26) & 24KB & 23.4ms & $9 \times 9$ & 30.50/0.8609 & 27.54/0.7523 & 26.87/0.7103 & 24.39/0.7169 & 27.65/0.8563 \\
		ShiftLUT-M (CVPR'26) & 38KB & 31.7ms & $17 \times 17$ & 30.77/0.8683 & 27.74/0.7582 & 26.98/0.7149 & 24.62/0.7272 & 28.18/0.8682 \\
		ShiftLUT-L (CVPR'26) & 104KB & 91.6ms & $65 \times 65$ & 31.33/0.8798 & 28.11/0.7686 & 27.21/0.7230 & 25.12/0.7487 & 29.16/0.8870 \\
		ShiftLUT-XL (CVPR'26) & 404.25 KB & 353.4ms & $65 \times 65$ & \underline{31.43/0.8832} & \underline{28.16/0.7714} & \underline{27.24/0.7257} & \textbf{25.27/0.7560} & \textbf{29.39/0.8919} \\
		\hline
		ShiftLUT-S + \textbf{AKQ+UWE} & 9.92 KB & 26.5ms & $9 \times 9$ & 30.49/0.8605 & 27.52/0.7520 & 26.85/0.7101 & 24.38/0.7166 & 27.61/0.8553 \\
		ShiftLUT-M + \textbf{AKQ+UWE} & 14.64 KB & 38.8ms & $17 \times 17$ & 30.76/0.8680 & 27.73/0.7581 & 26.97/0.7147 & 24.61/0.7270 & 28.15/0.8677 \\
		ShiftLUT-L + \textbf{AKQ+UWE} & 33KB & 110.4ms & $65 \times 65$ & 31.31/0.8794 & 28.09/0.7681 & 27.19/0.7223 & 25.09/0.7478 & 29.11/0.8860 \\
		ShiftLUT-XL + \textbf{AKQ+UWE} & 119.99 KB & 382.2ms & $65 \times 65$ & \textbf{31.45/0.8828} & \textbf{28.18/0.7709} & \textbf{27.25/0.7254} & \underline{25.25/0.7545} & \underline{29.34/0.8909} \\
		\hline
	\end{tabular}%
	}
	\caption{Quantitative comparison on 5 standard SISR test sets for an upscaling factor of $4\times$. The best and second-best results are marked in bold and underline, respectively.}
	\label{tab:sr_comparison}
\end{table*}

\begin{figure*}[t]
	\centering
	\includegraphics[width=\textwidth]{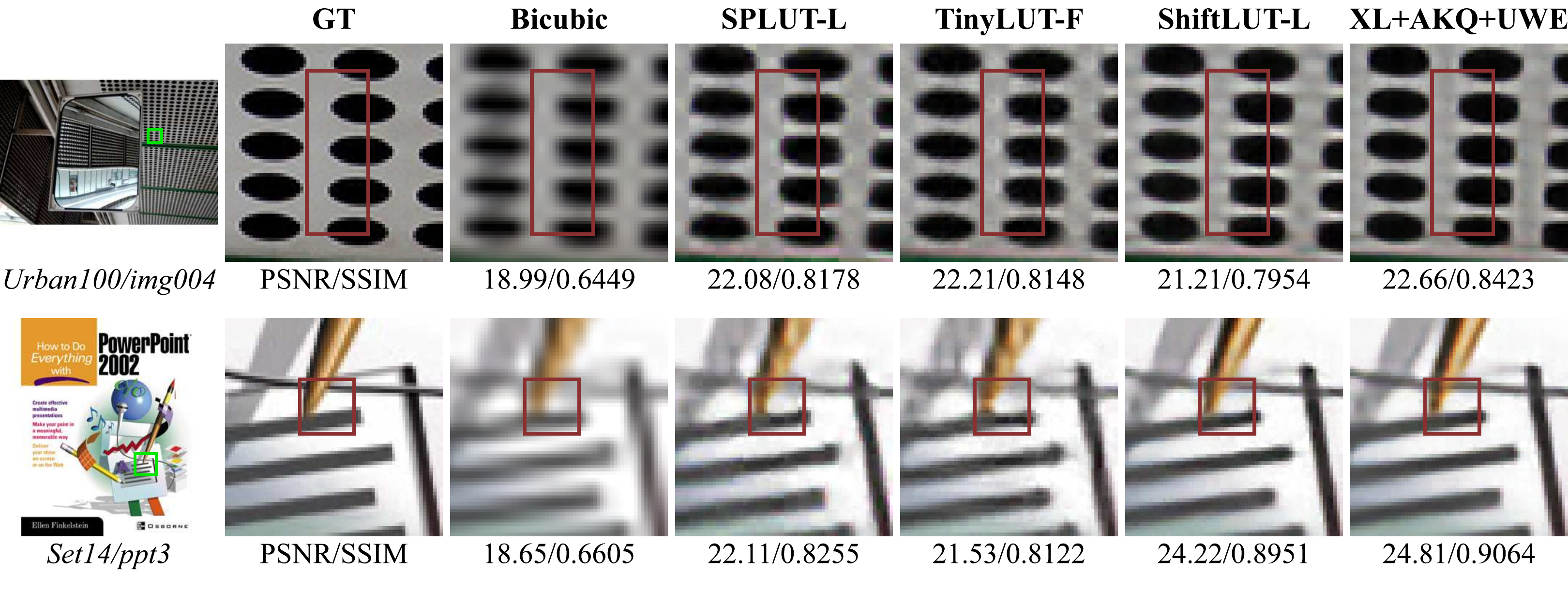}
	\caption{Qualitative $4\times$ super-resolution comparison on crops from Urban100 and Set14 (PSNR/SSIM on the Y channel). Green boxes locate each crop in the source image; red boxes mark the same subregion across methods.}
	\label{fig:qualitative_sr}
\end{figure*}

\begin{table*}[t]
	\centering
	\setlength{\tabcolsep}{2.5pt}
	\small
	\begin{tabular}{ccccccccc}
		\toprule
		\textbf{AKQ} & \textbf{UWE} & \textbf{Storage (KiB)} & \textbf{Storage saving} & \textbf{Set5} & \textbf{Set14} & \textbf{BSD100} & \textbf{Urban100} & \textbf{Manga109} \\
		\midrule
		                  &                  & 107.52 & 0\%     & 31.31 / 0.8799 & 28.10 / 0.7689 & 27.19 / 0.7232 & 25.12 / 0.7491 & 29.16 / 0.8874 \\
		                  & $\checkmark$     & 106.57 & 0.89\%  & 31.31 / 0.8800 & 28.10 / 0.7689 & 27.19 / 0.7230 & 25.11 / 0.7490 & 29.17 / 0.8874 \\
		$\checkmark$     &                  & 43.48  & 59.56\% & 31.29 / 0.8792 & 28.09 / 0.7681 & 27.18 / 0.7223 & 25.09 / 0.7475 & 29.13 / 0.8862 \\
		$\checkmark$     & $\checkmark$     & 33.38  & 68.95\% & 31.31 / 0.8794 & 28.09 / 0.7681 & 27.19 / 0.7223 & 25.09 / 0.7478 & 29.11 / 0.8860 \\
		\bottomrule
	\end{tabular}
	\caption{Component ablation of AKQ and UWE on ShiftLUT-L. The first row is vanilla EAS. Reconstruction quality is reported as PSNR/SSIM.}
	\label{tab:combined}
\end{table*}

Here $e(a,b)$ is the error contributed by a single segment whose endpoints are consecutive knots $a$ and $b$, i.e., the deviation of the true runtime values from the straight line drawn between $T[a]$ and $T[b]$:
\begin{align}
	e(a, b)                       & = \sum_{i=a}^{\min(b,D-1)} |T[i] - L_{a,b}(i)|, \label{eq:interval_error} \\
	\text{where} \quad L_{a,b}(i) & = T[a] + \tfrac{i - a}{b - a}\big(T[b] - T[a]\big).
\end{align}
The upper limit excludes the extra endpoint $D$ from the reconstruction objective. Because the segment error depends only on the curve and its two endpoints---not on the other knots---we precompute the errors for all pairs of positions in $\{0,\ldots,D\}$ in $O(D^2)$ time. Following the EAS error-bounded philosophy, the DP returns the smallest number of knots $K$ whose resulting MAE is at most $\varepsilon$.

\textbf{LUT Groups and Shared Knots.} For a fixed input component, its $C_{\text{out}}$ LUTs---one for each output channel---form a \emph{LUT group}. For example, each input channel of a pointwise LUT layer defines one group. The LUTs in a group use the same 64 runtime indices. Storing independent knot positions for every LUT would incur prohibitive overhead, so we compute shared positions that minimize the sum of interval errors across the group:
\begin{equation}
	e_{\text{shared}}(a, b) = \sum_{c=1}^{C_{\text{out}}} e^{(c)}(a, b),
\end{equation}
where $e^{(c)}(a,b)$ is the interval error for the LUT associated with output channel $c$. The unweighted objective used by the implementation is the aggregate MAE $\sum_j e_{\text{shared}}(k_j,k_{j+1})/(D C_{\text{out}})$. The DP therefore produces one set of positions per LUT group, while storing $C_{\text{out}}$ values at every knot. This amortizes the position overhead across the group.

\textbf{Storage Analysis.} For a pointwise LUT layer with $C_{\text{in}}$ input channels and $C_{\text{out}}$ output channels, storing $K$ shared knots requires $K \times C_{\text{out}}$ int8 values plus $K$ uint8 position indices, for a total of $K(C_{\text{out}}+1)$ bytes per LUT group. Uniform EAS chooses a potentially different stride $s_c$ for each LUT $c$ in the group and stores
\begin{equation}
	g(s_c)=
	\begin{cases}
		D, & s_c=1,\\
		\lfloor D/s_c\rfloor+1, & s_c>1
	\end{cases}
\end{equation}
values per LUT, with no stored positions because the strides make the positions implicit. Thus, exactly matching the exporter's selection rule, variable-knot storage is retained when
\begin{equation}
	K(C_{\text{out}}+1) \le \sum_{c=1}^{C_{\text{out}}} g(s_c).
\end{equation}
Otherwise, that LUT group falls back to vanilla uniform EAS using Eq.~\eqref{eq:uniform_error}, which is never larger than its dense representation. In practice this fallback is never triggered on the ShiftLUT-L backbone: every MSB LUT group uses variable-knot storage, and only the nine 2-bit depthwise LSB groups, whose four-value domain is enumerated in full under all compression methods, remain dense.

\subsection{Usage-Weighted Error}

The second limitation of EAS is that it weights all input indices equally when computing interpolation error, as shown in Figure~\ref{fig:eas_error}. In practice, query distributions are highly non-uniform: Figure~\ref{fig:rgb_hist} shows that DIV2K intensities concentrate in a few bands, which directly shapes the query frequencies of the first LUT layer, and Figure~\ref{fig:akq_uwe}(b) shows the resulting mismatch on a learned LUT, where large interpolation residuals occur at rarely queried indices while the frequently queried region is far more accurate. We therefore introduce \textbf{Usage-Weighted Error (UWE)}, which uses query frequencies when estimating reconstruction error without changing the stored LUT format.

\textbf{Calibration Histograms.} We run calibration images through the trained ShiftLUT model and record the quantized indices that would query each exported LUT. For LUT $c$ in group $t$, let $n_{t,c}(i)$ be the number of times index $i$ is queried during calibration. Each LUT histogram is normalized separately. We apply additive smoothing to obtain
\begin{equation}
	p_{t,c}(i) = \frac{n_{t,c}(i) + \eta}{\sum_{j=0}^{D-1} n_{t,c}(j) + D \cdot \eta}, \label{eq:calib_prob}
\end{equation}
where the additive pseudo-count $\eta$ prevents zero probabilities and blends sparse histograms toward uniform weighting. Larger $\eta$ weakens usage specialization, while smaller $\eta$ trusts the calibration distribution more strongly; we use $\eta=10^4$ in the main AKQ+UWE experiments. The calibration uses the first 100 DIV2K LR/X4 training images \cite{agustsson2017ntire}, with 4 random $48\times48$ patches per image and the 4 rotation augmentations used by the LUT inference ensemble.

\textbf{Weighting Error with Usage.} EAS estimates interpolation error by assigning equal weight to the absolute error at every LUT index; UWE instead weights each index by its query frequency. For a LUT group, the resulting reconstruction error is
\begin{equation}
	\text{MAE}_{\text{uwe}} = \frac{1}{C_{\text{out}}}
	\sum_{c=1}^{C_{\text{out}}}\sum_{i=0}^{D-1} p_{t,c}(i)
	\big|T_c[i]-\hat{T}_c(i)\big|.
\end{equation}
For indices that are rarely queried, $p_{t,c}(i)$ is small, so larger interpolation errors are tolerated. For frequently queried indices, even small errors are penalized. This reweights the error landscape to protect the indices that dominate actual inference.

\textbf{Epsilon Tuning.} Because UWE changes how reconstruction error is estimated, equal numerical values of $\varepsilon$ do not necessarily produce matched operating points for AKQ and AKQ+UWE; we therefore tune $\varepsilon$ separately for each method and compare the resulting operating points in the storage--PSNR plane.

\subsection{Combining AKQ and UWE}

AKQ and UWE are complementary and are integrated into a joint optimization. The usage-weighted criterion is incorporated directly into the dynamic-programming recurrence rather than applied as a post-hoc pruning step. Specifically, the shared interval error becomes
\begin{equation}
	e_{\text{uwe}}(a,b) = \sum_{c=1}^{C_{\text{out}}}
	\sum_{i=a}^{\min(b,D-1)} p_{t,c}(i)
	\big|T_c[i]-L^{(c)}_{a,b}(i)\big|,
\end{equation}
where $p_{t,c}(i)$ is obtained from Eq.~\eqref{eq:calib_prob}. The DP returns the smallest number of knots such that the normalized total $\sum_j e_{\text{uwe}}(k_j,k_{j+1})/C_{\text{out}}$ is at most $\varepsilon$. Because rarely queried index ranges are downweighted, the DP accepts coarser reconstruction in low-impact regions, yielding greater compression than uniform-error AKQ alone.

\section{Experiments}

\subsection{Experimental Setup}

We evaluate our method mainly on $4\times$ single-image super-resolution using the ShiftLUT backbone described in Section~3, and additionally on grayscale image denoising and JPEG image deblocking to assess generality. Models are trained on DIV2K \cite{agustsson2017ntire} in two stages: the restoration network and offset-prediction modules are first optimized jointly, then the predicted offsets are averaged and rounded to channel-wise integer shifts, which are fixed while the restoration weights are further optimized before LUT conversion. Each stage runs 200{,}000 iterations with the mean-squared error loss and Adam \cite{kingma2015adam} ($\beta_1{=}0.9$, $\beta_2{=}0.999$), the learning rate cosine-annealed \cite{loshchilov2017sgdr} from $5\times10^{-3}$ to $5\times10^{-4}$, the batch size set to 16, on random $48\times48$ low-resolution patches with aligned $192\times192$ high-resolution targets, augmented with random flips and $90^\circ$ rotations. Training was run on 4 RTX A6000 GPUs, and the random crop seed is not fixed. Each reported result is obtained from a single training run. All storage results report the raw bytes of LUT arrays and offset arrays after compression with $\varepsilon$ set to $0.38$, excluding JSON metadata and container overhead.

We evaluate on five standard SISR benchmark datasets: Set5 \cite{bevilacqua2012low}, Set14 \cite{zeyde2010single}, BSD100 \cite{martin2001database}, Urban100 \cite{huang2015single}, and Manga109 \cite{matsui2017sketch}. Low-resolution inputs are generated by bicubic downsampling ($4\times$). PSNR and SSIM are computed on the Y channel of the YCbCr color space, following common SISR evaluation practice \cite{lim2017enhanced,zhang2018image}.

Runtime uses a $320\times180$ low-resolution input on a OnePlus~9 with Snapdragon~888. The timed region excludes model loading and includes input extraction, the dense-LUT forward pass, pixel shuffle, and output conversion.

\subsection{Main Results}

Table~\ref{tab:sr_comparison} compares AKQ+UWE against state-of-the-art LUT-based and DNN-based $4\times$ super-resolution methods on five standard benchmarks, including DNN baselines FSRCNN \cite{dong2016accelerating}, VDSR \cite{kim2016accurate}, and QuickSRNet-S \cite{berger2023quicksrnet}, as well as LUT baselines SPLUT-L \cite{ma2022learning}, MuLUT \cite{li2022mulut}, RCLUT \cite{liu2023reconstructed}, SPF-LUT+DFC \cite{li2024look}, ECLUT \cite{yin2024efficient}, TinyLUT-F \cite{li2024tinylut}, AutoLUT \cite{xu2025autolut}, and HKLUT \cite{huang2023hundred}. Figure~\ref{fig:qualitative_sr} provides visual comparisons. AKQ+UWE retains essentially the full reconstruction quality of each ShiftLUT backbone while substantially shrinking its LUT storage: the compressed ShiftLUT-L is over $3\times$ smaller than the next-most-accurate prior LUT method (TinyLUT-F), and compressed ShiftLUT-XL further improves accuracy over ShiftLUT-L on all five benchmarks at a storage size close to the ShiftLUT-L EAS baseline. AKQ+UWE reduces on-disk storage and retains ShiftLUT's runtime memory footprint.

\subsection{Generalization to Denoising and Deblocking}

To verify that AKQ+UWE is not tied to super-resolution, we apply it to ShiftLUT backbones trained for grayscale Gaussian denoising \cite{zhang2017beyond,zhang2018ffdnet} and JPEG deblocking \cite{dong2015compression}. Results are shown in Tables~\ref{tab:denoising} and Table~\ref{tab:deblocking}.


\paragraph{Denoising.}
We evaluate grayscale denoising at noise level $\sigma=15$ on Set12 \cite{zhang2017beyond} and BSD68 \cite{martin2001database}. ShiftLUT-L with AKQ+UWE matches the accuracy of the published ShiftLUT-L with less storage, and ShiftLUT-XL with AKQ+UWE improves both benchmarks at competitive storage.

\paragraph{Deblocking.}
We evaluate JPEG deblocking under quality factor 10 on Classic5 and LIVE1 \cite{sheikh2006statistical}, using PSNR-B \cite{yim2010quality}. Because the published ShiftLUT-L results already include EAS compression loss, our finer-grained compression lets ShiftLUT-L with AKQ+UWE slightly surpass them with less than half the storage---along with all prior LUT-based methods and ARCNN \cite{dong2015compression}---and ShiftLUT-XL with AKQ+UWE improves further.

\begin{table}[t]
	\centering
	\small
	\setlength{\tabcolsep}{3pt}
	\begin{tabular}{lrrr}
		\toprule
		\textbf{Method} & \textbf{Storage} & \textbf{Set12} & \textbf{BSD68} \\
		\midrule
		DnCNN                          & 2220KB   & 32.86          & 31.73          \\
		\midrule
		MuLUT                          & 489KB    & 31.50          & 30.63          \\
		SPF-LUT+DFC                    & 596KB    & 32.01          & 31.09          \\
		TinyLUT-F                      & 187KB    & 32.22          & 31.20          \\
		ShiftLUT-L                     & 60KB     & 32.43          & 31.32          \\
		\midrule
		ShiftLUT-L + \textbf{AKQ+UWE}  & 56.7KiB  & 32.42          & 31.32          \\
		ShiftLUT-XL + \textbf{AKQ+UWE} & 96.2KiB  & \textbf{32.54} & \textbf{31.34} \\
		\bottomrule
	\end{tabular}
	\caption{Grayscale image denoising at noise level $\sigma=15$ (PSNR, dB). Baseline numbers are reproduced from \cite{DBLP:conf/cvpr/ZengYXHSZW26}. The best LUT-based result in each column is in bold.}
	\label{tab:denoising}
\end{table}

\begin{table}[t]
	\centering
	\small
	\setlength{\tabcolsep}{3pt}
	\begin{tabular}{lrr}
		\toprule
		\textbf{Method}           & \textbf{Storage (KiB)} & \textbf{Set5 PSNR} \\
		\midrule
		Uncompressed              & 217                    & 31.33                          \\
		DDM (TinyLUT)             & 172                    & 31.26                          \\
		Uniform (stride=2)        & 112                    & 31.33                         \\
		Uniform (stride=4)        & 58                     & 31.29                         \\
		EAS                       & 104                    & 31.33                         \\
		\midrule
		\textbf{AKQ+UWE}          & \textbf{33}            & \textbf{31.31}       \\
		\bottomrule
	\end{tabular}
	\caption{Comparison of LUT compression methods on ShiftLUT-L.}
	\label{tab:comparison}
\end{table}

\begin{figure}[!t]
	\centering
	\includegraphics[width=0.95\columnwidth]{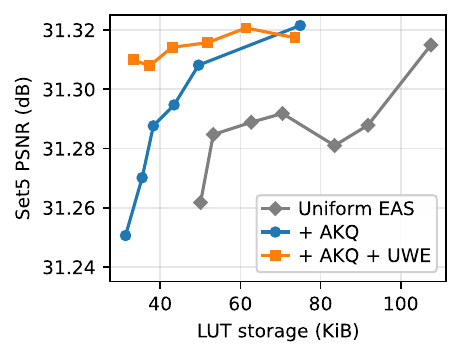}
	\caption{Set5 storage--quality trade-off for vanilla EAS, EAS with AKQ, and EAS with AKQ+UWE. Each curve spans multiple compression strengths.}
	\label{fig:storage_quality_frontier}
\end{figure}

\begin{table}[t]
	\centering
	\small
	\setlength{\tabcolsep}{3pt}
	\begin{tabular}{lrrr}
		\toprule
		\textbf{Method} & \textbf{Storage} & \textbf{Classic5} & \textbf{LIVE1} \\
		\midrule
		ARCNN                          & 415KB    & 28.76          & 28.77          \\
		\midrule
		MuLUT                          & 489KB    & 28.29          & 28.39          \\
		SPF-LUT+DFC                    & 596KB    & 28.62          & 28.61          \\
		TinyLUT-F                      & 187KB    & 28.74          & 28.67          \\
		ShiftLUT-L                     & 60KB     & 29.12          & 28.96          \\
		\midrule
		ShiftLUT-L + \textbf{AKQ+UWE}  & 22.5KiB  & 29.30          & 29.13          \\
		ShiftLUT-XL + \textbf{AKQ+UWE} & 78.6KiB  & \textbf{29.37} & \textbf{29.16} \\
		\bottomrule
	\end{tabular}
	\caption{Image deblocking under JPEG quality factor 10 (PSNR-B, dB). Baseline numbers are reproduced from \cite{DBLP:conf/cvpr/ZengYXHSZW26}. The best LUT-based result in each column is in bold.}
	\label{tab:deblocking}
\end{table}

\begin{table}[t]
	\centering
	\small
	\begin{tabular}{lrr}
		\toprule
		\textbf{Calib.\ Images} & \textbf{Storage (KiB)} & \textbf{Set5 PSNR} \\
		\midrule
		0                       & 43.48                  & 31.29              \\
		25                      & 37.02                  & 31.30              \\
		50                      & 34.93                  & 31.30              \\
		100                     & 33.38                  & 31.31              \\
		200                     & 31.91                  & 31.30              \\
		\bottomrule
	\end{tabular}
	\caption{Effect of calibration-set size on AKQ+UWE.}
	\label{tab:calibration_size}
\end{table}

\subsection{Ablation Studies}

\paragraph{Component contributions and storage--quality trade-off.}
Table~\ref{tab:combined} and Figure~\ref{fig:storage_quality_frontier} compare EAS with and without AKQ and UWE. At the representative operating point in Table~\ref{tab:combined}, AKQ alone reduces storage by roughly 60\% relative to vanilla EAS, and adding UWE raises the total reduction to about 70\%, with PSNR on all five benchmarks essentially unchanged. UWE reduces storage by only 0.89\% on its own and by a further 23.2\% when added to AKQ. The Set5 sweep over compression strengths in Figure~\ref{fig:storage_quality_frontier} confirms that these gains are not tied to one operating point: AKQ improves the trade-off across storage budgets, and UWE is most beneficial under tight budgets. The slight dip of AKQ+UWE below AKQ at the high-storage end is fluctuation from the small test set: UWE estimates query frequencies from a 100-image calibration set, and the empirical query distribution of the five Set5 images can deviate from these aggregate statistics, so indices Set5 queries more often than predicted incur slightly larger interpolation error.

You may notice Table~\ref{tab:combined} has different storage numbers for valinna EAS than Table~\ref{tab:sr_comparison}. Table~\ref{tab:combined} uses our reproduced EAS baseline. Tables~\ref{tab:sr_comparison} and~\ref{tab:comparison} use the published baseline. We export the official ShiftLUT-L checkpoint with the released code.

\paragraph{Calibration-set size.}
Table~\ref{tab:calibration_size} varies the amount of data used to estimate the UWE query distribution; the zero-image setting is unweighted AKQ. Storage drops steadily with more calibration images at stable Set5 PSNR, and the gain saturates around 100 images, which we therefore use in the main experiments.

\section{Conclusion}

Adaptive Knot Quantization replaces fixed strides with unevenly spaced knots that track LUT curvature. Usage-Weighted Error weights interpolation errors by calibration-set query frequency and is most useful with AKQ. Together they cut ShiftLUT-L LUT storage by 69\% at essentially unchanged reconstruction quality, preserve EAS-style load-time expansion, and add no per-pixel interpolation overhead. Denoising and deblocking results show that the method extends to other restoration architectures using linearly interpolated 1D LUTs.

\FloatBarrier


\section*{Acknowledgments}
This work was supported by the Natural Science Foundation of Jiangsu Province (Grant No. BK20241248), the National Natural Science Foundation of China (Grant No. 62402211, 62372223, U24A20330 and 625B1030), the Key R\&D Program of Xinjiang Uygur Autonomous Region (Grant No. 2025B03043-1), and Fundamental and Interdisciplinary Disciplines Breakthrough Plan of the Ministry of Education of China (No. JYB2025XDXM118). Jie Liu is the corresponding author.

\bibliography{ref}

\end{document}